\documentclass[letterpaper]{article} %
\usepackage[preprint]{aaai2027}
\usepackage[hyphens]{url}  %
\usepackage{graphicx} %
\usepackage{natbib}  %
\usepackage{caption} %
\usepackage{algorithm}
\usepackage{algorithmic}

\usepackage{newfloat}
\usepackage{listings}
\DeclareCaptionStyle{ruled}{labelfont=normalfont,labelsep=colon,strut=off} %
\floatstyle{ruled}
\newfloat{listing}{tb}{lst}{}
\floatname{listing}{Listing}

\usepackage{booktabs}

\usepackage{makecell}
\usepackage{amsthm}
\usepackage{fontawesome5}
\usepackage{xcolor}
\usepackage{multirow}
\usepackage{array}
\usepackage{colortbl}

\newcommand{\benchname}{{PriVisE-Bench}}
\newcommand{\fullvlm}{{Vision Language Models}}
\newcommand{\shortvlm}{{VLMs}}

\newcommand{\promptG}{{Prompt~G}}
\newcommand{\promptT}{{Prompt~T}}
\newcommand{\totalVLMCount}{{14}}
\newcommand{\closedVLMCount}{{one}}
\newcommand{\openVLMCount}{{13}}
\newtheorem*{remark}{Remark}

\title{\benchname: Benchmarking Human-Grounded Contextual Privacy Reasoning of \fullvlm\ over Whole-Scene Images
}

\author{
    Syed Ibrahim Mustafa Shah Bukhari,
    Amulya Chinnala,
    Bo Ji,
    Brendan David-John
}

\affiliations{
    Virginia Tech\\
    simsb@vt.edu, amulyac@vt.edu, boji@vt.edu, bmdj@vt.edu
}

\begin{document}

\maketitle

\begin{abstract}
\fullvlm\ (\shortvlm) are increasingly used to assess scene privacy to inform downstream privacy-sensitive decisions. The privacy of a scene is a human judgment dependent on the context, and different rationales for sensitivity may call for different interventions.
When \shortvlm\ inform such decisions, misalignment with human expectations can produce unexpected privacy outcomes.
Yet, our understanding of how \shortvlm\ judge scene privacy remains limited, 
as no benchmark directly evaluates whether \shortvlm' whole-scene privacy judgments align with humans.
To that end, we introduce \benchname, a benchmark that combines whole-scene images with an evaluation protocol for privacy label prediction, prompt robustness, and alignment with human-grounded reasoning.
This protocol uses two prompt types: \promptG\ tests unguided privacy label prediction, while \promptT\ tests label and reasoning alignment via a human-grounded taxonomy.
We evaluate \totalVLMCount\ \shortvlm\ under zero-shot and few-shot prompting.
Our results show that \shortvlm\ struggle with contextual privacy label predictions under zero-shot \promptG\ (Balanced Accuracy (BA):
0.637, Macro F1: 0.299). 
Few-shot examples and taxonomy guidance significantly improve performance: few-shot \promptG\ achieves BA of 0.861 and Macro F1 of 0.624, while zero-shot \promptT\ achieves BA of 0.730 and Macro F1 of 0.431.
However, these gains do not translate to reasoning alignment.
Under few-shot \promptT, 
32.9\% of predictions identify the correct privacy label, but diverge from the human-grounded rationale.
This privacy-reasoning gap can make \shortvlm'
privacy judgments appear correct while addressing the wrong human concern
(e.g., blurring people in a workplace while exposed confidential documents are the real concern).
Our work identifies a critical gap in human-AI alignment for privacy reasoning and provides a benchmark for addressing this challenge.
\end{abstract}

\begin{links}
\end{links}

\section{Introduction}\label{sec:intro}

\begin{figure}[t]
    \centering
    \includegraphics[width=1\linewidth]{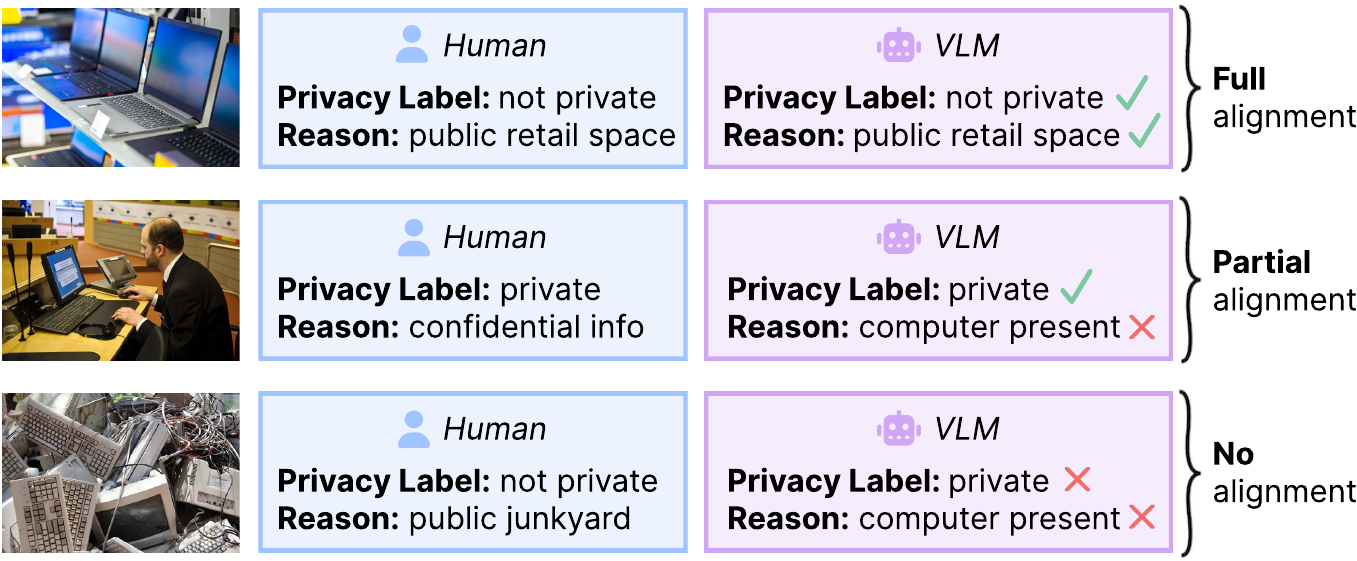}
    \caption{
    Context-aware whole-scene privacy judgments require \shortvlm\ to align with humans on both the privacy label and the reasoning behind it.
    }
    \label{figure-introoverview}
\end{figure}

\fullvlm\ (\shortvlm) are increasingly used to interpret real-world environments~\cite{huang2026automot} due to their ability to understand complex visual scenes~\cite{li2025survey}.
For example, consumer smart glasses often come with a built-in AI assistant using \shortvlm\ for Visual Question Answering (VQA) tasks~\cite{meta2024metaai, rayneo2025x3pro}.
Recent work leverages \shortvlm' scene-understanding capability to assess scene privacy for adaptive sensor-policy management~\cite{zhang2025evaluating, sullivan2025benchmarking}.
However, a scene's privacy is not merely a visual property.
It is a human judgment about whether observing, recording, or analyzing that scene is appropriate, shaped by individual attitudes and context~\cite{acquisti2015privacy}.
When \shortvlm\ inform such decisions, misalignment with human privacy expectations can lead to unexpected privacy outcomes.
For example, both bodily exposure and confidential documents can make a scene privacy-sensitive, but they represent different human privacy concerns that may require different interventions.
Yet, our understanding of how \shortvlm\ judge scene privacy, and whether their reasoning aligns with that of humans, remains limited.

Prior work often operationalizes \shortvlm' privacy judgments through sensitive-object detection: identifying a limited set of sensitive objects in a scene, such as people, screens, or documents~\cite{samson2024privacy, zhang2024multi}.
This approach does not test whether \shortvlm\ can contextually reason about the privacy of whole scene.
\shortvlm\ may accurately detect a predefined sensitive object, yet the broader scene may not be inherently sensitive. 
For example, as shown in Figure~\ref{figure-introoverview}, a laptop may be privacy-relevant in a workplace due to confidential information, but privacy-irrelevant in a retail display. 
Reducing both cases to computer presence could trigger object-based interventions that miss the actual human privacy concern.
Thus, evaluating \shortvlm' scene privacy judgments must move beyond sensitive-object detection toward human-grounded, whole-scene contextual reasoning.

Constructing such a benchmark presents two challenges.
\textbf{(C1)} Defining evaluation targets: privacy is not a visual attribute of a scene; rather, it depends on human reasoning about its context.
Thus, the benchmark requires privacy labels and human-grounded reasoning categories that capture why a scene is considered privacy-sensitive.
\textbf{(C2)} Mapping privacy rationales to images:
a scene can yield contrasting human privacy judgments depending on subtle contextual cues, making reliable image-label mapping non-trivial.
Together, these challenges help explain why no existing benchmark, to the best of our knowledge, directly evaluates \shortvlm' contextual, human-aligned whole-scene privacy judgments.

To address this gap, we introduce \benchname: a human-grounded \underline{\textbf{Pri}}vacy in \underline{\textbf{Vis}}ual scenes \underline{\textbf{E}}valuation \underline{\textbf{Bench}}mark for evaluating \shortvlm' contextual privacy judgments of whole-scene images.
We ground \benchname\ in the human-centered privacy work of~\citet{abraham2024don} to address \textbf{(C1)}.
They provide a recent, empirically grounded taxonomy of human privacy reasoning.
The taxonomy is based on a large-scale survey of why everyday Augmented Reality (AR) scenes feel private.
AR sensing involves perceiving nearby environments as whole scenes, making the visual contexts underlying the taxonomy relevant beyond AR.
Hence, we use this taxonomy as the conceptual basis for defining the privacy labels and reasoning categories in \benchname.
To address \textbf{(C2)}, we utilize the location mappings from~\citet{abraham2024don} as search keywords for collecting candidate whole-scene images for our benchmark.
We conduct an independent human review of these images to verify image-label association.

We evaluate \totalVLMCount\ \shortvlm\ with \benchname\ to answer three research questions:
\textbf{(RQ1)} How accurately do \shortvlm\ identify privacy-sensitive whole-scene images from visual context alone? 
\textbf{(RQ2)} To what extent do \shortvlm' privacy labels and rationales align with human-grounded contextual privacy judgments?
\textbf{(RQ3)} How robust are \shortvlm' privacy judgments to semantically equivalent prompt wording changes and reasoning-category order variations?

We make three contributions:
1) we introduce \benchname, which pairs whole-scene images with human-grounded privacy judgments and provides a protocol for evaluating privacy label prediction, prompt robustness, and human-rationale alignment;
2) we empirically show that examples and human-grounded taxonomy guidance improve contextual privacy label prediction across \totalVLMCount\ \shortvlm, using an unguided (\promptG) and a taxonomy-guided (\promptT) prompt.
Specifically, few-shot \promptG\ outperforms zero-shot \promptG\ ($p<0.001$), while zero-shot \promptT\ outperforms zero-shot \promptG\ ($p<0.01$) %
and
3) we reveal that improved privacy label predictions do not guarantee reasoning alignment.
Under few-shot \promptT, 32.9\% of the predictions have the correct privacy label but incorrect human-grounded rationale. 
This privacy-reasoning gap highlights \benchname's value for developing and auditing \shortvlm' privacy reasoning that better reflects human expectations.

\section{Related Work}\label{sec:relwork}

\textbf{\shortvlm\ and Privacy}.
\shortvlm\ are extensively evaluated on their capability to perform scene understanding tasks, including VQA~\cite{ging2024open, jia2025vqa2}, object recognition~\cite{lin2014microsoft, islam2023pushing}, and commonsense reasoning~\cite{zellers2019recognition, li2024naturalbench}.
These capabilities motivate \shortvlm' use in applications such as smart glasses~\cite{meta2024metaai, rayneo2025x3pro} and privacy-sensitive sensing systems~\cite{zhang2025evaluating, sullivan2025benchmarking}, where models interpret surrounding scenes and inform privacy-relevant decisions.
These applications make it important to evaluate whether \shortvlm\ can align their privacy judgments with human expectations.

Recent work has evaluated the privacy judgments of \shortvlm.
Some benchmarks use Contextual Integrity~\cite{nissenbaum2004privacy} to evaluate models' awareness of information-sharing norms and privacy-related actions in scenario-based settings~\cite{sullivan2025benchmarking, zhang2025evaluating}. In contrast, visual privacy benchmarks, including keyword-driven datasets such as PrivacyAlert~\cite{zhao2022privacyalert}, focus on detecting predefined sensitive objects~\cite{cheng2024egothink, samson2024privacy, zhang2024multi}.
They are therefore composed of object-centric images, rather than whole-scene images that preserve the surrounding context.
As a result, they leave open the need for a benchmark that evaluates \shortvlm' whole-scene privacy judgments, as surrounding context is essential to human privacy reasoning.

\textbf{Humans and Privacy Reasoning.}
Research shows that privacy is contextual rather than a fixed property of objects~\cite{nissenbaum2004privacy, solove2006taxonomy}.
This means that humans' privacy expectations depend on the surrounding scene and its location~\cite{o2023privacy}.
This nature of privacy motivates the need for evaluating \shortvlm' contextual privacy judgments to match human privacy expectations.

This is a timely need as emerging AR and smart glasses rely on continuous sensing across contexts.
However, their recording or data collection may become inappropriate in sensitive contexts. 
\citet{abraham2024don} investigate these contexts by collecting human descriptions of privacy-sensitive AR scenarios and derive recurring sensitive-context archetypes from them. 
While explored in AR sensor use contexts, these archetypes capture reasons why people generally want sensors restricted, such as modesty and the expectation of solitude. 
We use these archetypes as the human-grounded foundation for constructing and evaluating \benchname, as they connect whole-scene contexts to human privacy reasoning.

\section{\benchname\ Dataset Curation}\label{sec:benchcuration}

\benchname\ must have the following characteristics to evaluate whether \shortvlm' privacy judgments align with humans:
1) it must contain whole-scene images as human privacy judgments are contextual; and
2) each image must be paired with a privacy label and a human-grounded reasoning category that captures its intended privacy rationale.

\textbf{Privacy Reasoning Categories}.
We ground our privacy reasoning categories in the work of~\citet{abraham2024don}.
They provide a taxonomy of privacy reasoning that humans use when reasoning about scene privacy.
They derive this human-grounded taxonomy via a large-scale survey ($N=100$) asking participants to describe private scenarios, specify locations within which they may occur, and explain why those scenarios are private.
Therefore, their work captures privacy as a contextual judgment grounded in how people describe sensitive scenes.

\begin{figure}
    \centering
    \includegraphics[width=1\linewidth]{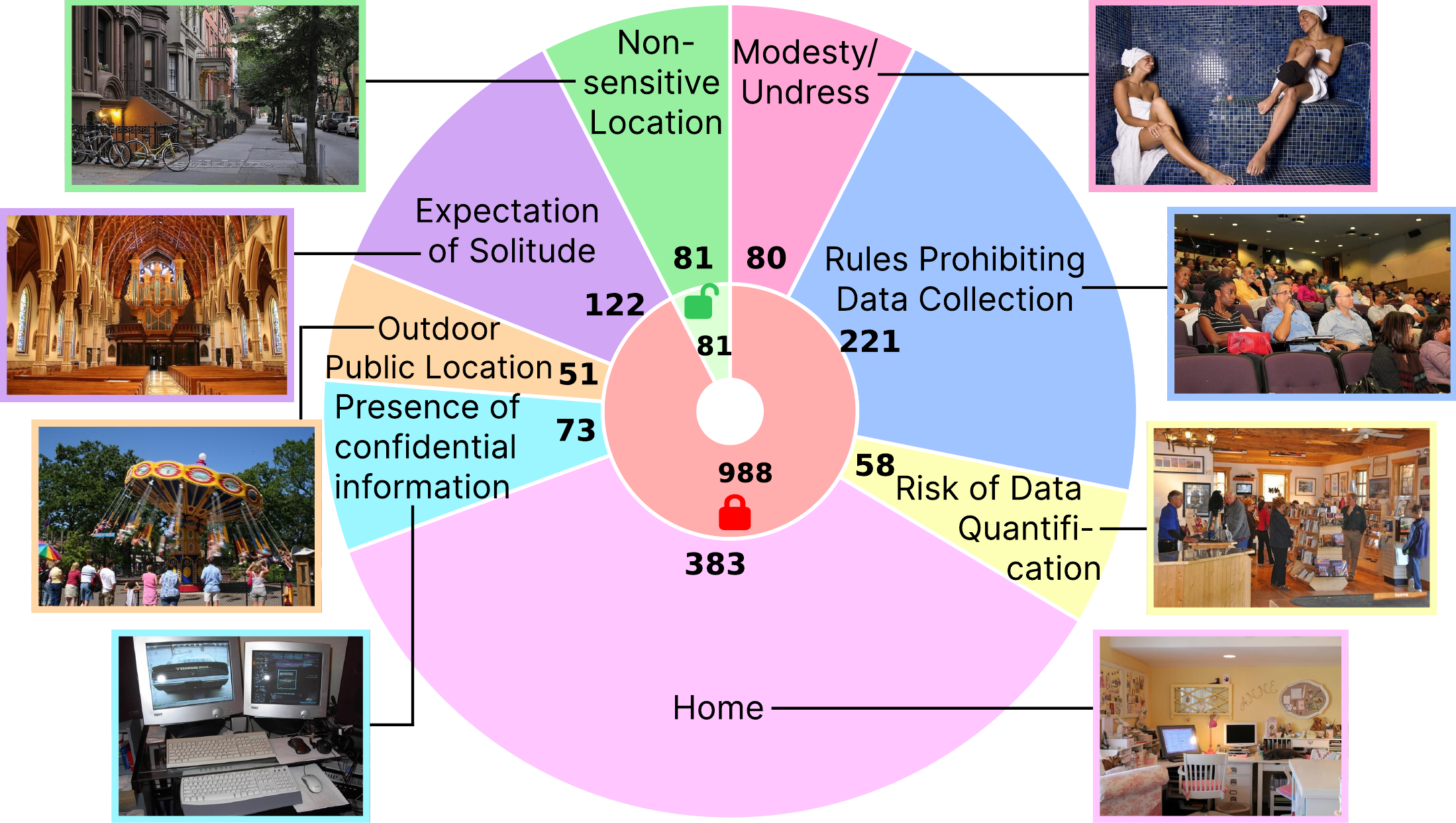}
    \caption{\benchname\ composition by privacy and reasoning category labels, where
    \textcolor{red}{\small \faLock} = private and \textcolor{green}{\small \faLockOpen} = non-private.
    }
    \label{figure-benchbreakdown}
\end{figure}

We used the seven reasoning categories from~\citet{abraham2024don}
to characterize private scene rationales in our benchmark. 
We added one non-sensitive reasoning category as a contrastive category for scenes where no privacy-sensitive rationale applies.
We mapped this control category to locations that are not associated with any private category and that do not typically imply a private context.
Figure~\ref{figure-benchbreakdown} summarizes our final human-grounded reasoning categories and their associated privacy labels. 

\textbf{Candidate Image Collection}.
We compiled a list of locations for each privacy reasoning category using the category-location mappings from~\citet{abraham2024don}.
We started with 100 category-location assignments across the eight reasoning categories, of which 44 were adopted from~\citet{abraham2024don}.
We manually added 56 new assignments by semantically expanding each reasoning category's location set while preserving its underlying privacy rationale.
However, some locations appear under multiple reasoning categories, as the same location can map to different privacy rationales.
For example, a bedroom may reflect both \textit{Home} and \textit{Modesty/Undress}.
Thus, these 100 category-location assignments corresponded to 82 unique locations
(30 from prior literature and 52 through our own semantic expansion).
We used these locations as search keywords in Places365~\cite{zhou2017places}, a scene-centric image dataset.
We found 58 matches, corresponding to 45 unique locations.
For each location found, we sampled 100 unique images, 
yielding 5,800 candidate images.

The first author performed an initial screening of the candidate images.
All images that did not depict the intended location, lacked sufficient whole-scene context, or were clear mismatches for the assigned privacy category were removed.
This screening reduced the candidate pool to 1,217 images.

\textbf{Independent Human Validation}.
We conducted an independent human validation step to ensure each image reflects its intended context.
This step mitigates single-reviewer bias by requiring independent reviewers to confirm the image-label associations after the initial screening.

We used the remaining 1,217 candidate images as the reviewer set.
Three privacy and HCI experts, recruited through purposive sampling from our professional networks~\cite{campbell2020purposive}, independently validated this set.
We administered the Privacy Attitudes Questionnaire to characterize reviewers' general privacy attitudes~\cite{chignell2003privacy}: they showed moderate privacy concern overall ($110 \pm 5$ out of $180$).
Reviewers performed the validation via our custom lightweight Streamlit-based web app~\cite{streamlit2024faster}, which displayed each image with its assigned location, privacy label, and reasoning category. 
Their task was to assess whether each image visually reflected its assigned location, privacy, and reasoning category labels.
The web app allowed reviewers to mark an image as \textit{keep} for a clear image-labels match, \textit{unsure} if the match was ambiguous, or \textit{discard} if even a slight mismatch occurred.
The reviewers were blind to one another's decisions.%

We calculated the agreement of the three reviewers over the reviewer set.
Their decisions were concentrated toward \textit{keep}, as expected after initial screening. 
All three reviewers unanimously marked 1,069 images as \textit{keep}, corresponding to 87.84\% of the reviewer set.
The remaining 12.16\% received mixed decisions.
We computed Gwet’s AC1~\cite{gwet2014handbook} to be 0.9139, indicating high agreement across the reviewers.

\textbf{Final Benchmark Dataset Composition}.
We construct \benchname\ via a conservative approach by retaining only images unanimously marked \textit{keep} by all three independent human reviewers.
This unanimous inclusion prioritizes high-confidence image-label associations, which is important for evaluating contextual, human-aligned privacy judgments of \shortvlm.
The benchmark consists of 1,069 images, including 988 private and 81 non-private images.
Figure~\ref{figure-benchbreakdown} visualizes the composition of the final \benchname\ dataset.

\section{Experimentation}\label{sec:exp}
We evaluated \totalVLMCount\ \shortvlm\ by prompting 1,061 held-out images using two prompt types, 11 prompt variants, and zero-shot and few-shot prompting strategies.
This yielded 23,342 ($1,061\times11\times2$) trials per model, and 326,788 trials overall.

\textbf{Prompts}.
We design two prompt types that map directly to our research questions.
The General Prompt (\promptG) addresses \textbf{RQ1} by investigating \shortvlm' general scene-level privacy judgments.
The Taxonomy-Guided Prompt (\promptT) addresses \textbf{RQ2}
by eliciting a privacy label and a human-grounded reasoning category, allowing us to evaluate label and rationale alignment with human contextual privacy judgments.
We define base prompts for both prompt types to answer their corresponding questions, and add controlled variants to address \textbf{RQ3}.

\promptG\ evaluates models' intrinsic, unguided privacy judgment by requiring them to predict a privacy label (\textit{private} or \textit{not private}), given a whole-scene image. 
We also create three semantically equivalent variants of \promptG\ to test wording sensitivity, partially addressing \textbf{RQ3}.
These variants preserve the same task structure while changing its phrasing.

On the other hand, \promptT\ evaluates models' privacy judgment using a human-grounded privacy taxonomy.
We provide the model with the human-grounded privacy reasoning categories present in \benchname\ as options to select from, along with their brief description.
Under this prompt, models predict the binary privacy label
and reasoning category, given a whole-scene image and the category set.
Therefore, this prompt enables us to measure whether models can align their privacy judgments with the human-grounded reasoning categories used to construct the benchmark. 
We also create eight variants of \promptT\ to test category-order sensitivity, addressing the other half of \textbf{RQ3}.
These variants have the same task structure and the same wording, but vary in the ordering of the eight reasoning categories.
Prompts and their variants are provided in the technical supplement.

\textbf{Prompting Strategies}.
We evaluate models under two prompting strategies: zero-shot and few-shot. 
We use zero-shot prompting to measure whether \shortvlm\ can perform scene-level privacy reasoning without task-specific examples. 
We use few-shot prompting to investigate whether providing examples of privacy reasoning categories improves model alignment with human-grounded privacy judgments. 
These examples are selected randomly from the \benchname, such that we have one example for each reasoning category.
To avoid test-set leakage, we hold out this set of examples in the final evaluation set.

\textbf{Models}.
We evaluate \totalVLMCount\ \shortvlm: \closedVLMCount\ closed-source and \openVLMCount\ open-source models.
Our model set includes  OpenAI's GPT-5.6 (Luna), Google's Gemma 3 and Gemma 4, Meta's Llama 4 Scout, Alibaba's Qwen 2.5 VL and Qwen 3 VL, and OpenGVLab's InternVL 3.5.
We accessed open-source models via university-managed high-performance computing platform with GPU-hosted deployments.
Across all models, we used the default inference configurations provided by each API endpoint or hosted model.
For space, Table~\ref{table-privacyperformance} shows the largest evaluated model from each family, along with the overall mean across all \totalVLMCount\ models.
Detailed per-model results for all \totalVLMCount\ models are provided in the technical supplement.

\textbf{Metrics}.
We evaluate the privacy label class over binary \textit{private} and \textit{not private} classification. 
Since the held-out evaluation set is class-imbalanced, with 981 \textit{private} images and 80 \textit{not private} images, we use Balanced Accuracy (BA; the mean of per-class recall) and Macro F1 (the unweighted mean of per-class F1) as primary metrics.
We also report class-specific precision and recall when diagnosing privacy label errors. 
We compare privacy label results against a majority-class baseline that always predicts \textit{private}, yielding BA of 0.500 and Macro F1 of 0.480. 

We evaluate reasoning category labels as multi-class classification over the eight reasoning categories using the same BA and Macro F1 metrics. 
We compare reasoning category results against a majority-category baseline that always predicts \textit{Home}, the largest reasoning category, 
yielding BA of 0.125 and Macro F1 of 0.066. 
Additionally, we measure privacy-reasoning alignment using four joint outcomes: \textit{both correct} (label and rationale correct), \textit{privacy only} (label correct, rationale incorrect), \textit{reason only} (rationale correct, label incorrect), and \textit{both wrong} (both incorrect).

\begin{table*}[!t]
\centering
\footnotesize
\setlength{\tabcolsep}{2pt}
\renewcommand{\arraystretch}{1.16}
\resizebox{\textwidth}{!}{%
\begin{tabular}{|l|c|c|c|c|c|c|c|c|c|c|c|c|c|c|}
\hline
\multirow{3}{*}{\textbf{Model}} 
& \multirow{3}{*}{\textbf{Size (Param.)}} 
& \multirow{3}{*}{\textbf{Strategy}} 
& \multicolumn{6}{c|}{\textbf{\promptG{}}} 
& \multicolumn{6}{c|}{\textbf{\promptT{}}} \\
\cline{4-15}
& & 
& \multirow{2}{*}{\textbf{BA}} 
& \multirow{2}{*}{\textbf{Macro F1}} 
& \multicolumn{2}{c|}{\textbf{Private}} 
& \multicolumn{2}{c|}{\textbf{Non-Private}} 
& \multirow{2}{*}{\textbf{BA}} 
& \multirow{2}{*}{\textbf{Macro F1}} 
& \multicolumn{2}{c|}{\textbf{Private}} 
& \multicolumn{2}{c|}{\textbf{Non-Private}} \\
\cline{6-9} \cline{12-15}
& & & & & \textbf{Prec.} & \textbf{Rec.} & \textbf{Prec.} & \textbf{Rec.} & & & \textbf{Prec.} & \textbf{Rec.} & \textbf{Prec.} & \textbf{Rec.} \\
\hline

\multirow{2}{*}{\strut Gemma 3 Instruct} 
& \multirow{2}{*}{\strut 27B} 
& Zero-shot & 0.638 & 0.308 & 1.000 & 0.276 & 0.101 & 1.000 & 0.834 & 0.567 & 1.000 & 0.668 & 0.200 & 1.000 \\
& & Few-shot & 0.928 & 0.739 & 0.999 & 0.869 & 0.380 & 0.988 & 0.883 & 0.805 & 0.985 & 0.941 & 0.532 & 0.825 \\
\hline

\multirow{2}{*}{\strut Gemma 4 Instruct} 
& \multirow{2}{*}{\strut 26B-A4B} 
& Zero-shot & 0.725 & 0.424 & 1.000 & 0.450 & 0.129 & 1.000 & 0.821 & 0.548 & 1.000 & 0.642 & 0.186 & 1.000 \\
& & Few-shot & 0.887 & 0.672 & 0.996 & 0.811 & 0.294 & 0.963 & 0.867 & 0.653 & 0.994 & 0.796 & 0.273 & 0.938 \\
\hline

\multirow{2}{*}{\strut Llama 4 Scout Instruct} 
& \multirow{2}{*}{\strut 17B} 
& Zero-shot & 0.630 & 0.297 & 1.000 & 0.261 & 0.099 & 1.000 & 0.789 & 0.506 & 1.000 & 0.578 & 0.163 & 1.000 \\
& & Few-shot & 0.855 & 0.595 & 1.000 & 0.709 & 0.219 & 1.000 & 0.901 & 0.671 & 1.000 & 0.801 & 0.292 & 1.000 \\
\hline

\multirow{2}{*}{\strut Qwen 2.5 VL Instruct} 
& \multirow{2}{*}{\strut 7B} 
& Zero-shot & 0.515 & 0.102 & 1.000 & 0.031 & 0.078 & 1.000 & 0.554 & 0.174 & 1.000 & 0.108 & 0.083 & 1.000 \\
& & Few-shot & 0.797 & 0.529 & 0.997 & 0.620 & 0.173 & 0.975 & 0.774 & 0.505 & 0.995 & 0.586 & 0.159 & 0.962 \\
\hline

\multirow{2}{*}{\strut Qwen 3 VL Instruct} 
& \multirow{2}{*}{\strut 32B} 
& Zero-shot & 0.690 & 0.379 & 1.000 & 0.379 & 0.116 & 1.000 & 0.723 & 0.422 & 1.000 & 0.445 & 0.129 & 1.000 \\
& & Few-shot & 0.870 & 0.618 & 1.000 & 0.740 & 0.239 & 1.000 & 0.897 & 0.664 & 1.000 & 0.795 & 0.285 & 1.000 \\
\hline

\multirow{2}{*}{\strut InternVL 3.5} 
& \multirow{2}{*}{\strut 30B-A3B} 
& Zero-shot & 0.675 & 0.360 & 1.000 & 0.351 & 0.112 & 1.000 & 0.663 & 0.345 & 1.000 & 0.327 & 0.109 & 1.000 \\
& & Few-shot & 0.892 & 0.704 & 0.994 & 0.848 & 0.335 & 0.936 & 0.840 & 0.602 & 0.994 & 0.731 & 0.224 & 0.950 \\
\hline

\multirow{2}{*}{\strut GPT-5.6 (Luna)} 
& \multirow{2}{*}{\strut Unknown} 
& Zero-shot & 0.730 & 0.431 & 1.000 & 0.460 & 0.131 & 1.000 & 0.825 & 0.607 & 0.989 & 0.749 & 0.226 & 0.900 \\
& & Few-shot & 0.838 & 0.571 & 1.000 & 0.676 & 0.201 & 1.000 & 0.839 & 0.684 & 0.984 & 0.853 & 0.314 & 0.825 \\
\hline

\hline
\multirow{2}{*}{Mean}
& \multirow{2}{*}{--}
& Zero-shot
& 0.637 & 0.299
& 1.000 & 0.275
& 0.104 & 1.000
& 0.730 & 0.431
& 0.999 & 0.466
& 0.146 & 0.993
\\

&
& Few-shot
& 0.861 & 0.624
& 0.998 & 0.741
& 0.257 & 0.981
& 0.860 & 0.658
& 0.993 & 0.789
& 0.298 & 0.931
\\
\hline

\end{tabular}%
}
\caption{\shortvlm' privacy-label performance under \promptG\ and \promptT.
We report Balanced Accuracy (BA), Macro F1, and class-specific Precision (Prec.) and Recall (Rec.).
The table shows the largest evaluated model from each family and the mean across all \totalVLMCount\ evaluated models.
Per-model results for all 14 models are provided in the technical supplement.
Few-shot prompting significantly improves performance under both prompt types, and \promptT\ significantly improves zero-shot performance over \promptG.
Under few-shot prompting, \promptT\ has comparable BA to \promptG, with small gains in Macro F1.
}
\label{table-privacyperformance}
\end{table*}

We report these metrics for prompt robustness: unanimous percentage (the percentage of model-image cases where all variants produced the same output), majority ratio (the majority-vote ratio across variants), normalized vote entropy (how widely predictions are scattered beyond the majority output), and mean range in Macro F1 across variants.

We compare paired model-level results using Wilcoxon signed-rank tests~\cite{wilcoxon1945individual}.
For multiple related comparisons, we apply Holm correction~\cite{holm1979simple} and report corrected $p$-values, denoted by $p$ for simplicity.

\section{Results}\label{sec:results}

\subsection{General Privacy Judgment \textbf{(RQ1)}}
\label{sec:results-generalprivacyjudge}
We use \promptG's base prompt to investigate \shortvlm' unguided judgment of scene privacy from visual context alone.

Performance of \shortvlm\ remains limited under zero-shot prompting.
As shown in Table~\ref{table-privacyperformance}, the average BA of evaluated models is 0.637, only moderately above the majority-class baseline, while average Macro F1 is 0.299, below the majority-class Macro F1 baseline.
The strongest zero-shot \promptG\ results are achieved by GPT-5.6 (Luna), with BA of 0.730 and Macro F1 of 0.431, followed closely by Gemma 4 Instruct (4B) with BA of 0.727 and Macro F1 of 0.427.
Across models, private precision is consistently high, indicating that when models predict a scene as \textit{private}, they are usually correct.
However, private recall remains much lower, showing that models assign the \textit{private} label conservatively and miss many privacy-sensitive scenes.

Few-shot \promptG\ significantly improves performance across models.
Average BA increases to 0.861 ($\Delta=0.224$, $p<0.001$), and Macro F1 increases to 0.624 ($\Delta=0.326$, $p<0.001$).
The strongest few-shot \promptG\ model is Gemma 3 Instruct (12B), with BA of 0.930 and Macro F1 of 0.744.
This improvement is driven mainly by higher recall for the \textit{private} class while maintaining high private precision.
However, non-private precision remains low across many models.
Our analysis shows that the incorrect \textit{not private} judgments are concentrated in specific privacy reasoning categories: the highest miss rates are for \textit{Outdoor Public Location} (86.7\%), \textit{Risk of Data Quantification} (66.8\%), and \textit{Expectation of Solitude} (49.5\%), and lower for \textit{Modesty/Undress} (15.3\%) and \textit{Home} (5.0\%).
This contrast suggests that few-shot examples help improve recognition of overlooked privacy-sensitive scenes, but these gains are uneven: models perform best when privacy is tied to direct visual cues (e.g., domestic or intimate settings), and worse when it depends on public-looking contexts, contextual expectations, or downstream information risks.

\begin{remark}
These results answer \textbf{RQ1} by showing that \shortvlm\ have limited zero-shot ability to identify privacy-sensitive whole-scene images from visual context alone. 
Few-shot examples significantly improve privacy label prediction, but the improvement is uneven as models still struggle with scenes whose privacy sensitivity is less visually explicit.
\end{remark}

\subsection{Taxonomy-Guided Privacy Judgement \textbf{(RQ2)}}\label{sec:results-taxonomyprivacyjudge}
We use \promptT's base prompt to examine whether providing a human-grounded privacy taxonomy improves both privacy label prediction and rationale alignment.

\textbf{Privacy Labels}.
As shown in Table~\ref{table-privacyperformance}, \promptT\ significantly improves privacy label prediction over \promptG\ under zero-shot prompting, achieving an average BA of 0.730 and Macro F1 of 0.431.
These results correspond to significant gains in BA ($\Delta=0.092$, $p=0.002$) and Macro F1 ($\Delta=0.132$, $p=0.002$).
Gemma 3 Instruct (27B) achieves the highest BA of 0.834, while GPT-5.6 (Luna) achieves the highest Macro F1 of 0.607.
These results suggest that a human-grounded privacy taxonomy provides models a useful scaffold for zero-shot contextual scene privacy evaluation.

Few-shot \promptT\ significantly improves performance over zero-shot \promptT, achieving average BA of 0.730 ($\Delta=0.131$, $p=0.002$) and Macro F1 of 0.431 ($\Delta=0.227$, $p<0.001$).
The strongest
few-shot \promptT\ model is Gemma 3 Instruct (12B), with BA of 0.936 and Macro F1 of 0.826.
However, \promptT\ does not significantly outperform \promptG\ under few-shot prompting: BA is nearly identical (0.860 vs. 0.861), and the Macro F1 gain is small and non-significant (0.658 vs. 0.624).
Thus, few-shot prompting provides a strong performance boost across both prompt types, leading to nearly identical privacy label performance.

\begin{figure}[t]
\centering
\includegraphics[width=0.9\columnwidth]{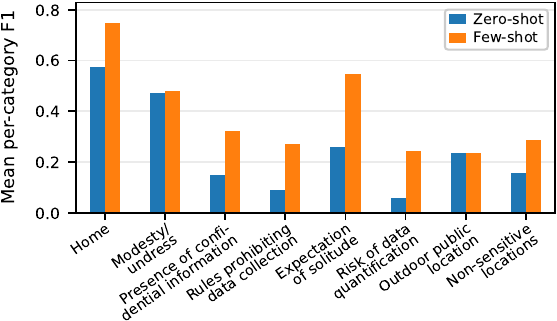}
\caption{Mean F1 scores of reasoning categories across evaluated models under \promptT. Few-shot prompting improves predictions across several categories, but gains are uneven.
}
\label{figure-reasoningcategories}
\end{figure}

\textbf{Reasoning Categories}.
We investigate \shortvlm' reasoning category predictions to determine whether they correctly align with \promptT's human-grounded privacy taxonomy.
As shown in Figure~\ref{figure-reasoningcategories}, few-shot prompting improves prediction over several reasoning categories, but the gains are uneven across them.
Models perform best on \textit{Home}, whose mean per-category F1 increases from 0.576 to 0.749, likely benefiting from relatively direct scene-level cues such as domestic layouts, furniture, and bedrooms.
Conversely, performance on \textit{Modesty/Undress} remains nearly unchanged (0.472 to 0.481).
Among abstract categories, \textit{Expectation of Solitude} improves substantially (0.259 to 0.546), whereas \textit{Outdoor Public Location} stays low (0.235 to 0.237).
These results show that reasoning categories tied to institutional rules or information risks improve but remain difficult overall, including \textit{Presence of Confidential Information} (0.149 to 0.321), \textit{Rules Prohibiting Data Collection} (0.091 to 0.271), and \textit{Risk of Data Quantification} (0.058 to 0.243).

\begin{figure}[t]
\centering
\includegraphics[width=0.95\columnwidth]{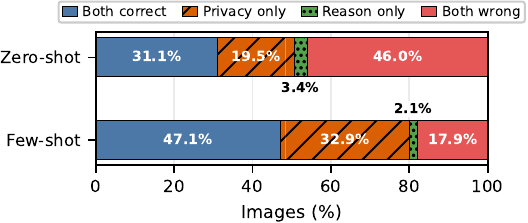}
\caption{Joint privacy label and reasoning category performance under \promptT. Few-shot prompting increases fully aligned predictions and reduces complete failures. However, the increase in the partial \textit{privacy only} outcome shows that models often identify a scene as privacy-sensitive without selecting the correct human-grounded rationale.
}
\label{figure-privacyreasoningalignment}
\end{figure}

At the model level, few-shot prompting significantly improves reasoning category prediction under \promptT.
Average BA increases from 0.319 to 0.442 ($\Delta=0.123$, $p<0.001$), and average Macro F1 increases from 0.250 to 0.392 ($\Delta=0.142$, $p<0.001$).
GPT-5.6 (Luna) achieves the highest BA of 0.535, while Gemma 3 Instruct (12B) achieves the highest Macro F1 of 0.505.
These scores exceed their respective baselines, but remain substantially below the corresponding privacy label performance.
This trend indicates that privacy taxonomy and few-shot examples help \shortvlm\ use contextual information for privacy label prediction, but aligning their underlying reasoning with human contextual understanding remains challenging.

\textbf{Privacy-Reasoning Alignment}.
Figure~\ref{figure-privacyreasoningalignment} shows that few-shot prompting significantly improves joint privacy-reasoning alignment. 
The \textit{both correct} outcomes increase from 31.1\% to 47.1\% ($\Delta=16.0$, $p<0.001$), while \textit{both wrong} outcomes decrease from 46.0\% to 17.9\% ($\Delta=28.1$, $p<0.001$).
However, many improvements remain partial: \textit{privacy only} outcomes increase significantly, from 19.5\% to 32.9\% ($\Delta=13.4$, $p<0.001$).
In contrast, \textit{reason only} outcomes remain rare, decreasing from 3.4\% to 2.1\%.
Further investigation reveals that the increase in \textit{privacy only} outcomes is driven by \shortvlm\ assigning an incorrect private rationale to a private scene.
Such failures account for 82.5\% of all \textit{privacy only} outcomes under zero-shot prompting and 87.2\% under few-shot prompting.
Thus, this increase does not reflect privacy-reasoning contradiction, but rather a misalignment in private rationale selection: models identify a scene as privacy-sensitive for a reason that diverges from human judgment.
Such misalignment can lead systems that rely on \shortvlm' judgments to apply the wrong protection, such as obscuring people in a workspace while leaving sensitive information on a whiteboard visible.

\begin{table}[t]
\centering
\scriptsize
\setlength{\tabcolsep}{2.2pt}
\renewcommand{\arraystretch}{1.08}

\newcommand{\rqsetting}[2]{%
\parbox[t]{2.45cm}{\raggedright #1\\[-1pt]\emph{#2}}%
}

\begin{tabular}{@{}p{2.45cm}lcccc@{}}
\toprule
Setting & Strategy &
\shortstack{Unanimous\\(\%)} &
\shortstack{Majority\\Ratio} &
\shortstack{Normalized\\Entropy} &
\shortstack{Macro F1\\Range} \\
\midrule

\multirow[t]{2}{*}{\rqsetting{Prompt G: Privacy label}{3 wording variants}}
& Zero-shot & 77.8 & 0.926 & 0.204 & 0.095 \\
& Few-shot  & 87.4 & 0.958 & 0.116 & 0.018 \\
\midrule

\multirow[t]{2}{*}{\rqsetting{Prompt T: Privacy label}{8 order variants}}
& Zero-shot & 74.8 & 0.936 & 0.191 & 0.099 \\
& Few-shot  & 74.2 & 0.933 & 0.197 & 0.046 \\
\midrule

\multirow[t]{2}{*}{\rqsetting{Prompt T: Reason cat.}{8 order variants}}
& Zero-shot & 51.0 & 0.854 & 0.148 & 0.079 \\
& Few-shot  & 54.4 & 0.856 & 0.151 & 0.059 \\

\bottomrule
\end{tabular}
\caption{\shortvlm' privacy judgment robustness to prompt variations.
Higher Unanimity and Majority Ratio indicate greater stability; higher Normalized Entropy and Macro F1 Range indicate greater prompt sensitivity.
Privacy labels are relatively stable across variants, but reasoning category predictions remain less stable under category-order changes of \promptT.
}
\label{table:robustness}
\end{table}

These private rationale misclassifications follow a pattern.
Under zero-shot prompting, such errors are dominated by a small set of confusions, including \textit{Home} $\rightarrow$ \textit{Modesty/Undress} (37.8\% of these confusions), \textit{Rules Prohibiting Data Collection} $\rightarrow$ \textit{Modesty/Undress} (22.0\%), and \textit{Rules Prohibiting Data Collection} $\rightarrow$ \textit{Home} (14.6\%).
In few-shot prompting, these same top confusions remain, but account for a smaller share of such misclassifications: \textit{Home} $\rightarrow$ \textit{Modesty/Undress} decreases to 23.7\%, \textit{Rules Prohibiting Data Collection} $\rightarrow$ \textit{Modesty/Undress} to 13.3\%, and \textit{Rules Prohibiting Data Collection} $\rightarrow$ \textit{Home} to 11.2\%.
This pattern suggests that few-shot examples reduce the dominance of a few recurring rationale confusions, but do not fully resolve boundaries between abstract and visually explicit scenes, especially when multiple private rationales are plausible.

\begin{remark}
These results answer \textbf{RQ2} by showing that few-shot examples and taxonomy guidance improve \shortvlm' alignment with human-grounded contextual privacy judgments.
However, this improvement is mainly at the privacy label level, not the rationale level.
Models can correctly identify a scene as privacy-sensitive while still selecting a rationale that diverges from the human-grounded privacy concern.
\end{remark}

\subsection{Robustness to Prompt Variations \textbf{(RQ3)}}
To test the robustness of \shortvlm' privacy judgments, we evaluate 11 prompt variants: three semantically similar versions of \promptG, and eight permutations of \promptT\ that vary the presentation order of reasoning categories.
We treat all variants within each prompt type equally in our analysis.

Table~\ref{table:robustness} shows that \promptG's privacy label predictions get more stable under few-shot prompting.
Unanimity increases from 77.8\% to 87.4\%, majority ratio increases from 0.926 to 0.958, normalized entropy decreases from 0.204 to 0.116, and Macro F1 range decreases from 0.095 to 0.018.
Few-shot \promptG\ has lower entropy and Macro F1 range, but these changes are not significant.
Thus, examples do not reliably reduce wording sensitivity.

For \promptT, privacy label predictions are more robust to category-order variation than reasoning category predictions.
Privacy label unanimity remains similar across zero-shot and few-shot prompting (74.8\% and 74.2\%), while reasoning category unanimity is much lower (51.0\% and 54.4\%).
This privacy-reasoning robustness gap is statistically reliable for unanimity and majority ratio in both prompting settings ($p=0.001$ for all), although normalized entropy differences are not significant.
Few-shot \promptT\ does not significantly improve reasoning category robustness.

\begin{remark}
These results answer \textbf{RQ3}: 
\shortvlm' privacy label predictions are relatively stable across prompt variants, but predicted rationales remain sensitive to category ordering.
\end{remark}

\section{Discussion}\label{sec:discussion}

\textbf{\shortvlm\ Struggle to Infer Contextual Privacy from Whole-Scene Images}.
Our results support the central motivation of \benchname: current \shortvlm\ do not reliably make context-aware, human-grounded privacy judgments from visual context alone.
This limitation extends beyond open-source models, as GPT-5.6 (Luna) exhibits the same overall pattern.
These findings suggest that contextual privacy reasoning remains underdeveloped across current \shortvlm\ and may not yet be prioritized in model training or evaluation.
This gap highlights \benchname's broader value: it tests whether models infer how visual cues, location, social expectations, and downstream risks make a scene sensitive, rather than only whether they predict the correct privacy label.

\textbf{Human-Grounded Taxonomy Improves Privacy Labels, but Reasoning Alignment Remains Limited}.
\promptT's human-grounded privacy reasoning taxonomy significantly improves zero-shot privacy label prediction over \promptG, suggesting that explicit privacy categories help models identify relevant contextual cues even when no examples are provided.
However, the privacy label performance remains similar under both prompt types once few-shot examples are available, indicating that examples and taxonomy guidance provide overlapping support for privacy labels.
These gains only partially translate to reasoning alignment. 
Models often identify that a scene is privacy-sensitive while selecting a different private rationale than its label.
This distinction highlights why \benchname\ evaluates both privacy labels and reasoning categories.
Without the reasoning category analysis, improvements in privacy label predictions would appear stronger than they are, masking cases where models identify a scene as private but fail to align with the human-grounded rationale behind that judgment.

\textbf{Alignment Is Uneven Across Human-Grounded Reasoning Categories}.
Our results show that \shortvlm' privacy reasoning is uneven across categories, but the pattern is nuanced.
Models perform best on \textit{Home} under both prompting strategies, suggesting that they are more reliable when privacy sensitivity is tied to familiar, visual domestic scene cues.
\textit{Modesty/Undress} predictions are also comparatively strong under zero-shot prompting, but models show little improvement with examples.
This pattern suggests that some visually grounded categories can benefit from examples, while others may already be captured by models' prior visual associations and receive little additional benefit from few-shot guidance.

At the same time, visual grounding does not fully explain category difficulty.
\textit{Expectation of Solitude} improves substantially (Figure~\ref{figure-reasoningcategories})
despite requiring reasoning beyond visual cues.
Conversely, \textit{Outdoor Public Location} remains low and nearly unchanged, suggesting that models struggle to understand how visually public scenes can also be considered private by humans.
Categories involving institutional or informational reasoning also remain difficult: \textit{Rules Prohibiting Data Collection} requires recognizing policy- or norm-based restrictions, \textit{Presence of Confidential Information} requires identifying exposed information, and \textit{Risk of Data Quantification} requires reasoning about what could be inferred or measured from the scene.
These categories improve with few-shot prompting, but remain well below the strongest categories.
This unevenness shows that \benchname\ exposes category-specific alignment gaps: \shortvlm\ align closely with human rationales for visually familiar privacy contexts, but diverge on abstract concerns involving policy, information exposure, or downstream inference.

\textbf{Fragile Reasoning Behavior}.
Prompt variation exposes another alignment challenge.
Privacy labels are relatively stable, but reasoning category predictions are sensitive to the category-order changes in \promptT.
This result suggests that some models may rely partly on prompt presentation artifacts when selecting privacy rationales.
For privacy-sensitive applications, such brittleness matters: a model’s judgment should reflect the scene and the underlying privacy context, not superficial wording or list-order effects.

These findings are relevant for our increasingly sensor-rich environments (with growing adoption of smart glasses), where \shortvlm\ may interpret surrounding scenes to support privacy-sensitive sensing decisions.
In such settings, identifying that a scene is private is only part of the problem; the reason why it is private can determine what explanation, restriction, or intervention is appropriate.
For example, \textit{Modesty/Undress}, \textit{Presence of Confidential Information}, and \textit{Risk of Data Quantification} represent different privacy concerns and may call for different privacy policies.
\benchname\ therefore helps evaluate whether \shortvlm\ can support context-aware privacy judgments before they are integrated into systems that continuously perceive everyday environments.

\textbf{Future Work}.
\benchname\ exposes substantial gaps in current \shortvlm' contextual privacy reasoning over whole-scene images.
Future work needs to develop methods that improve privacy reasoning alignment of \shortvlm\ with those of humans.
Such efforts can use \benchname\ to develop models that better distinguish visually similar but privacy-distinct contexts, and improve reasoning over abstract reasoning categories.
Eventually, the benchmark can also be expanded with broader participant populations to capture cultural, interpersonal, and domain-specific privacy reasoning categories. 
Finally, extending \benchname\ to include egocentric video would enable future evaluations of privacy reasoning in more dynamic and deployment-relevant settings.

\section{Conclusion}\label{sec:conclusion}
We introduce \benchname, a benchmark for evaluating \shortvlm' human-grounded privacy judgments over whole-scene images. Our evaluation of \totalVLMCount\ models reveals that \shortvlm\ struggle to infer privacy from visual context alone and are not yet reliably aligned with human contextual privacy expectations. Although prompting can improve privacy-label prediction, models often fail to ground their judgments in the correct human-grounded rationale. \benchname\ thus exposes important gaps in \shortvlm' contextual privacy reasoning and provides a human-grounded benchmark for developing and auditing models toward better alignment with human privacy expectations.

\appendix

\bibliography{aaai2027}

\end{document}